\documentclass[10pt,journal,twoside]{IEEEtran}

\usepackage{cite}
\usepackage{hyperref}
\hypersetup{colorlinks=true,citecolor=blue}
\usepackage{amsmath}
\usepackage{amssymb}
\usepackage{amsfonts}
\usepackage{amsthm}
\usepackage{booktabs}
\usepackage{multirow}
\usepackage{tabularx}
\usepackage{array}
\usepackage{graphicx}
\graphicspath{{figs/}{figs/analysis/}{figs/case_analysis/}{authors/}{figs/authors/}{./}}
\usepackage[table]{xcolor}
\usepackage{url}
\usepackage{enumitem}
\usepackage{algorithm}
\usepackage{algorithmic}
\usepackage{balance}
\usepackage{placeins}
\usepackage[normalem]{ulem}

\definecolor{h2mtpShade}{HTML}{EAF2FB}

\theoremstyle{definition}
\newtheorem{definition}{Definition}

\newcommand{\modelname}{H\textsuperscript{2}MTP}

\begin{document}

\title{H\textsuperscript{2}MTP: Hierarchical Hyperbolic Learning with\\Predictive Route Contrast for Trajectory Prediction}

\author{Jiayang~Wu\textsuperscript{*}, Yonghao~Wu\textsuperscript{*}, Wensheng~Gan\textsuperscript{\ensuremath{\dagger}}, and~Philip~S.~Yu,~\IEEEmembership{Life~Fellow,~IEEE}

\thanks{This research was supported in part by the National Natural Science Foundation of China (No. 62272196) and the Guangzhou Basic and Applied Basic Research Foundation (No. 2024A04J9971). \textsuperscript{*}Jiayang Wu and Yonghao Wu contributed equally. \textsuperscript{\ensuremath{\dagger}}Wensheng Gan is the corresponding author.}

\thanks{Jiayang Wu is with Westlake University, Hangzhou, China (e-mail: csjywu1@gmail.com).}
\thanks{Yonghao Wu is with South China Normal University, Guangzhou, China (e-mail: yonghaowu369@gmail.com).}
\thanks{Wensheng Gan is with Jinan University, Guangzhou, China (e-mail: wsgan001@gmail.com).}
\thanks{Philip S. Yu is with the University of Illinois Chicago, Chicago, IL, USA (e-mail: psyu@uic.edu).}%
}

\markboth{IEEE Transactions on Pattern Analysis and Machine Intelligence}%
{Wu \MakeLowercase{\textit{et al.}}: \modelname{}: Hierarchical Hyperbolic Learning with Predictive Route Contrast}

\maketitle

\begin{abstract}
Predicting future trajectories from Global Positioning System (GPS) traces underpins intelligent routing, fleet dispatch, and urban traffic control. Real-world urban mobility observations, however, are highly unevenly distributed space: major arterials are densely sampled, whereas residential streets and infrequent turns have few observations. Single-resolution encoders face an inherent granularity tradeoff—fine grids preserve street-level detail but yield unreliable estimates when samples are scarce, while coarse grids stabilize estimation at the cost of obscuring local route distinctions. Existing multi-scale methods process resolutions in parallel or merge them via flat concatenation, overlooking the strict parent-child containment relationships among regional, neighborhood, and local grids. As a result, these methods struggle to distinguish trajectories that share a corridor before diverging onto local streets.
To address this limitation, we propose Hierarchical Hyperbolic Learning for Multi-Scale Trajectory Prediction (H\textsuperscript{2}MTP), a dual-geometry framework aligning each modality with its native manifold. Continuous kinematics and road topology remain in Euclidean space, while nested three-scale grids are embedded in a Poincar\'e ball ($\kappa$ = -1) whose exponential volume growth accommodates hierarchical branching. Hierarchical Scale Transmission (HST) cascades dense parent states downward through learned gates to reinforce sparse local cells without erasing local dynamics, while training-only Hyperbolic Multi-Scale Predictive Contrast (HMPC) aligns observed states with recorded continuations and repels feasible route alternatives generated by Dijkstra's algorithm across all three scales with zero inference overhead. Across six real-world datasets, H\textsuperscript{2}MTP ranks first on 23 of 24 prediction metrics (reducing Mean Absolute Error (MAE) by up to 21.9\%) and all 12 masked recovery metrics, with the largest gains under sparse observations and winding routes. Code is available at \url{https://github.com/csjywu1/H2MTP}.
\end{abstract}


\IEEEpeerreviewmaketitle

\section{Introduction} \label{sec:intro}

Accurate trajectory prediction (forecasting the future geographic coordinates of a moving vehicle or pedestrian from its observed GPS history) is a cornerstone capability for real-time navigation, ride-hailing dispatch, adaptive signal timing, and urban traffic management~\cite{zheng2015trajectory}. Over the past decade, deep spatiotemporal models have progressed from recurrent sequence encoders and historical-attention  mechanisms~\cite{feng2018deepmove,yang2020flashback,wang2020dhtr} to road-aware Transformers and large-scale trajectory foundation models~\cite{si2023trajbert,lin2024trajfm,zhu2025unitraj,wei2025transfertraj}.
Despite increasingly expressive temporal backbones, these approaches confront a pervasive structural property of urban mobility data: spatial observations are heavily skewed across a city. High-volume arterial corridors and popular intersections are traversed thousands of times, whereas side streets, infrequent turns, and suburban connectors accumulate only a handful of training traces.

\begin{figure}[!b]
\centering
\includegraphics[width=\columnwidth]{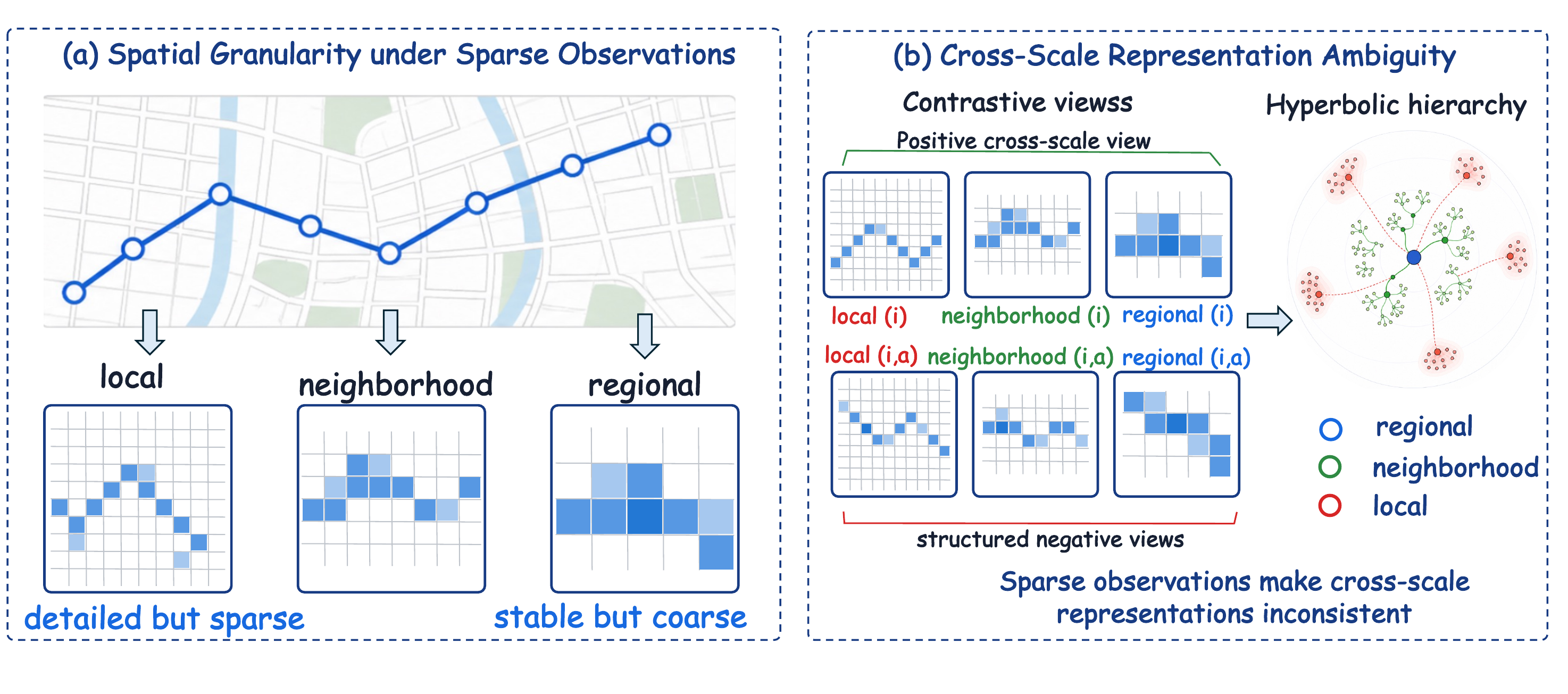}
\caption{Multi-scale trajectory prediction under uneven observations. (a) Spatial granularity under sparse observations. (b) Cross-scale representation ambiguity.}
\label{fig:data_challenges}
\end{figure}

Because of this spatial skew, any single-resolution discretization faces an unavoidable dilemma. A fine spatial grid preserves the road-level precision required to separate parallel lanes and adjacent turns, yet most of its cells receive too few visits in the training data to learn reliable motion dynamics. Conversely, a coarse grid pools trajectories over wide areas to yield stable transition statistics, yet blurs away the exact street geometry governing the next few positions. Multi-resolution spatial grids offer an intuitive remedy by spanning a range of spatial scales~\cite{lin2017feature,ronneberger2015u,liu2021swin}.
Conventional multi-scale designs, however, encode resolutions in parallel and fuse them via flat concatenation or linear summation. This flat treatment overlooks two structural bottlenecks inherent to city-scale trajectory forecasting, as illustrated in Fig.~\ref{fig:data_challenges}.

\textbf{First, scale-asymmetric observation sparsity destabilizes fine-scale representation learning.} Every local grid cell sits inside a unique neighborhood cell, which in turn sits inside a unique regional cell. When a trajectory enters a sparsely observed local cell, parallel scale encoders cannot exploit this explicit containment hierarchy to borrow statistical strength from well-observed parent regions without indiscriminately averaging out fine-grained local motion (Fig.~\ref{fig:data_challenges}(a)). Effective multi-scale forecasting requires an explicit, selective top-down mechanism that transfers context from well-observed parent cells to sparsely observed child cells while preserving trajectory-specific local dynamics whenever fine-scale observations are plentiful.

\textbf{Second, cross-scale branching ambiguity confounds flat representation spaces and pointwise regression.} A single regional heading encompasses multiple neighborhood corridors, and each corridor branches into numerous local streets. Trajectories sharing the same regional direction routinely diverge into distinct local continuations. Flat Euclidean encoders struggle to embed this exponentially branching containment tree without severe distortion due to geometric crowding~\cite{nickel2017poincare,sala2018tradeoffs}, either collapsing distinct local routes together or severing their connection to shared macroscopic corridors. In addition, standard coordinate regression penalizes only pointwise geometric deviations from the ground-truth trace and provides no explicit repulsive signal to separate the recorded continuation from other plausible road-network alternatives that share the same corridor (Fig.~\ref{fig:data_challenges}(b)).

Recognizing that these two bottlenecks stem from a single root cause (a mismatch between data geometry and representation space) leads directly to a unified dual-geometry design. Continuous kinematic quantities (displacements, elapsed time, and metric coordinates) reside naturally on a flat Euclidean manifold, whereas nested spatial containment (Region $\supset$ Neighborhood $\supset$ Local) forms a tree whose node count grows exponentially with depth. In the Poincar\'e ball model of hyperbolic geometry, volume grows exponentially with radius and tree-like hierarchies can be embedded with markedly lower distortion than in Euclidean space of equal dimension~\cite{nickel2017poincare,ganea2018hyperbolic,peng2022hyperbolic}. The dual-geometry design therefore matches each structure to its corresponding geometry by representing continuous motion in Euclidean space and nested spatial containment in hyperbolic space.

Grounded in this insight, we propose \textbf{\modelname{}}, a hierarchical hyperbolic learning framework for multi-scale trajectory prediction. A Euclidean motion-and-road backbone encodes continuous displacements, timestamps, and graph-propagated road embeddings. On top of this motion stream, \textbf{Hierarchical Scale Transmission (HST)} encodes regional, neighborhood, and local grids sequentially in a Poincar\'e ball with shared curvature $\kappa$ = -1. At each finer level, HST injects both the aligned parent-cell embedding and the parent trajectory state through a learned sigmoid gate, reinforcing sparse local cells without erasing distinctive fine-scale dynamics. To resolve cross-scale branching ambiguity, \textbf{Hyperbolic Multi-Scale Predictive Contrast (HMPC)} supervises all three hyperbolic states during training by pulling each observed state toward its recorded future grid sequence while pushing it away from feasible road-constrained route alternatives generated by Dijkstra's algorithm~\cite{dijkstra1959note}. Crucially, both target encoding and the construction of route alternatives are strictly training-only: at test time, \modelname{} requires only the observed prefix and road graph and runs in $O(od^2 + Hd)$ time, linear in the sequence lengths, without quadratic attention or graph search.

Extensive experiments across six real-world urban trajectory datasets spanning diverse cities, road topologies, sampling intervals, and mobility modes demonstrate consistent, substantial improvements. Compared against the strongest competing baseline, \modelname{} achieves the lowest error on 23 of 24 prediction metrics, lowering Mean Absolute Error (MAE) by up to 21.9\% on Xi'an and 11.3\% on WorldTrace, while also outperforming every baseline across all 12 metrics on masked trajectory recovery. Controlled component ablations, road-constrained route-alternative audits, and qualitative road-network rollouts verify the complementary roles of HST and HMPC. Our main contributions are summarized as follows:
\begin{itemize}[leftmargin=1.4em]
    \item \textbf{Geometry-Aligned Multi-Scale Formulation.} We formalize urban trajectory prediction over strictly nested regional, neighborhood, and local spatial grids coupled with continuous road-aligned motion. By separating Euclidean kinematics from a hyperbolic containment manifold, the formulation addresses sparse-cell instability and cross-scale branching distortion within a unified framework.
    \item \textbf{Gated Hierarchical Scale Transmission and Predictive Route Contrast.} We design \modelname{}, integrating top-down gated HST---which selectively transfers dense parent-scale context into sparse child representations---with training-only HMPC, which contrasts observed states with road-constrained route alternatives generated by Dijkstra's algorithm across all three spatial scales without adding inference latency.
    \item \textbf{Comprehensive Empirical and Mechanistic Validation.} Across six urban trajectory benchmarks and two tasks (future prediction and masked recovery), \modelname{} reduces prediction MAE by up to 21.9\% and recovery MAE by up to 7.2\% relative to the strongest baseline. Fine-grained ablations and route-alternative diagnostics further confirm the complementary contributions of gated top-down scale transmission and multi-scale hard-negative route contrast.
\end{itemize}

The remainder of this paper is organized as follows. Section~\ref{sec:related} reviews related literature and synthesizes the open research gaps. Section~\ref{sec:preliminary} formalizes the aligned multi-scale tasks and Poincar\'e ball preliminaries. Section~\ref{sec:framework} details the \modelname{} architecture, training objective, algorithm, and complexity. Section~\ref{sec:experiment} presents experiments, ablations, mechanistic diagnostics, and efficiency analyses. Section~\ref{sec:conclusion} discusses broader implications and concludes the paper.

\section{Related Work} \label{sec:related}

To contextualize \modelname{}, this section surveys three closely connected research threads, including urban trajectory forecasting and foundation models, road-network and multi-scale spatial representation, and hyperbolic contrastive learning, before summarizing the specific gaps addressed by our work.

\subsection{Trajectory Prediction, Recovery, and Foundation Models}

Trajectory forecasting infers future geographic motion from historical observations. Foundational sequence models relied on Long Short-Term Memory (LSTM)~\cite{hochreiter1997lstm} and Gated Recurrent Unit (GRU)~\cite{cho2014gru} networks, later enhanced by Transformer backbones~\cite{vaswani2017attention} and spatiotemporal transition matrices conditioned on elapsed time and geographic displacement~\cite{liu2016strnn}.
In human mobility and next-location modeling, DeepMove~\cite{feng2018deepmove} introduces historical attention to capture multi-level periodicities, Flashback~\cite{yang2020flashback} retrieves past hidden states sharing similar spatiotemporal contexts, and GETNext~\cite{yang2022getnext} builds global trajectory-flow graphs to guide discrete Point-of-Interest (POI) transitions. In parallel, autonomous-driving motion forecasting encodes local high-definition maps and multi-agent interactions via vectorized polylines (VectorNet~\cite{gao2020vectornet}), lane graphs (LaneGCN~\cite{liang2020lanegcn}), query-centric Transformers (QCNet~\cite{zhou2023qcnet}), guided intention querying (MTR++~\cite{shi2024mtrpp}), historical prediction attention (HPNet~\cite{tang2024hpnet}), and decoupled directional intentions (DeMo~\cite{zhang2024demo}). These autonomous-driving predictors focus on dense short-range agent interactions within local intersections rather than sparse city-scale road-network trajectories.

Recent city-scale mobility research has broadened toward trajectory recovery, generative synthesis, and universal trajectory foundation models. For sparse GPS reconstruction, DHTR~\cite{wang2020dhtr} couples deep sequence-to-sequence recovery with Kalman-filter calibration, RNTrajRec~\cite{chen2023rntrajrec} incorporates road-network topology into a spatiotemporal Transformer, and TrajBERT~\cite{si2023trajbert} adapts Bidirectional Encoder Representations from Transformers (BERT) with spatial-temporal refinement for implicit sparse trajectories. Generative mobility models such as ControlTraj~\cite{zhu2024controltraj} leverage denoising diffusion with topological guidance for realistic GPS synthesis, while TrajLearn~\cite{nadiri2025trajlearn} integrates generative mobility flows over mixed-resolution hexagonal tessellations. At the foundation-model scale, TrajFM~\cite{lin2024trajfm} and its NeurIPS successor TransferTraj~\cite{wei2025transfertraj} target cross-region and multi-task vehicle trajectory transferability, UniTraj~\cite{zhu2025unitraj} learns universal representations from billion-scale global traces, and TrajWeaver~\cite{wang2026trajweaver} enables conditional trajectory prediction and recovery under unstable context availability. Across these paradigms, spatial states are typically encoded in flat Euclidean spaces without modeling parent-child containment across nested spatial resolutions.

\subsection{Road-Network and Multi-Scale Spatial Representation}

Learning expressive road-network embeddings underpins city-scale trajectory understanding. Early random-walk methods such as node2vec~\cite{grover2016node2vec} capture graph proximity, whereas Graph Convolutional Networks (GCN)~\cite{kipf2016gcn} aggregate neighborhood features over road graphs. To reflect urban functional hierarchy, HRNR~\cite{wu2020hrnr} builds a three-level road hierarchy across segments, structural regions, and functional zones; DualGraph~\cite{zhang2023dualgraph} models both pairwise and higher-order road transitions; and LightPath~\cite{yang2023lightpath} achieves scalable path representation via sparse relational reasoning. Recently, START~\cite{jiang2023start} combines temporal regularities and travel semantics via self-supervised pretraining, GREEN~\cite{zhou2025green} demonstrates the complementarity of grid and road expressions through cross-view alignment, and MM-Path~\cite{xu2025mmpath} introduces multi-modal, multi-granularity path representation learning.

Beyond road graphs, multi-scale spatial modeling is widely studied in computer vision through feature pyramids~\cite{lin2017feature}, encoder-decoder skip hierarchies~\cite{ronneberger2015u}, and shifted-window Transformers~\cite{liu2021swin}. In geographic analysis, however, changing spatial aggregation alters statistical distributions---a phenomenon formalized as the Modifiable Areal Unit Problem~\cite{buzzelli2020maup}. Simply running parallel encoders across grid sizes and concatenating their outputs ignores the strict set-inclusion geometry of urban grids: every fine local cell lies strictly inside a neighborhood cell and a regional cell. Without directed parent-to-child transmission, flat fusion either leaves sparse fine-scale cells under-regularized or dilutes local road distinctions with indiscriminate coarse averaging.

\subsection{Contrastive Learning and Hyperbolic Representation}

Self-supervised contrastive learning extracts discriminative representations directly from unlabeled structure~\cite{jing2020selfsupervised}. Contrastive Predictive Coding (InfoNCE)~\cite{oord2018cpc}, instance discrimination~\cite{chen2020simclr}, and momentum queues~\cite{he2020moco} have inspired trajectory contrastive methods for similarity search (TrajCL~\cite{chang2023trajcl}), joint road--trajectory alignment (JCLRNT~\cite{mao2022jointly}), and personalized trajectory forecasting (CCML~\cite{zhao2024ccml}).
Yet standard trajectory contrast builds pairs from augmented views or random in-batch samples in Euclidean space. Random in-batch trajectories rarely share the same regional corridor or origin-destination pair as the anchor, making them easy negatives that fail to teach a predictor how to discriminate between plausible competing local turns.

Hyperbolic geometry has emerged as a principled manifold for hierarchical representation learning because its volume grows exponentially with radius, enabling low-distortion tree embeddings even in low dimensions~\cite{nickel2017poincare,sala2018tradeoffs,peng2022hyperbolic}.
Foundational hyperbolic architectures extend neural layers, recurrent units, and graph message passing to the Poincar\'e ball and Lorentz models~\cite{ganea2018hyperbolic,chami2019hgcn,shimizu2021hyperbolic}. Recent breakthroughs further generalize hyperbolic learning to vision backbones (fully hyperbolic convolutional networks~\cite{bdeir2024fully} and hyperbolic surveys~\cite{mettes2024hyperbolic}), scalable hyperbolic Transformers (HypFormer~\cite{yang2024hypformer}), and hyperbolic contrastive or entailment objectives (HCL~\cite{ge2023hyperboliccontrast}, MERU~\cite{desai2023meru}, and compositional entailment learning~\cite{pal2025compositional}). Despite these advances across vision, language, and static graphs, hyperbolic geometry has not been combined with gated top-down grid transmission and road-constrained predictive route contrast for continuous urban trajectory forecasting.

\subsection{Summary of Research Gaps and Positioning}

Synthesizing the literature above exposes three critical, interconnected gaps that directly motivate \modelname{}. First, existing trajectory prediction and foundation models~\cite{feng2018deepmove,si2023trajbert,lin2024trajfm,zhu2025unitraj,wei2025transfertraj} operate in flat Euclidean latent spaces, where parallel multi-scale grids fail to exploit explicit parent-child spatial containment to stabilize sparsely visited local cells. Second, recent multi-granularity and dual-view trajectory methods~\cite{zhou2025green,xu2025mmpath} align grids and road segments via flat cross-view contrast without providing a gated coarse-to-fine information channel or leveraging hyperbolic geometry to accommodate exponential spatial branching. Third, existing trajectory contrastive objectives~\cite{mao2022jointly,chang2023trajcl,zhao2024ccml} rely on in-batch negatives or stochastic perturbations rather than road-feasible competing continuations, leaving fine-grained branching ambiguity unresolved at junctions. \modelname{} closes all three gaps coherently within a single dual-geometry architecture. It retains Euclidean space strictly for continuous kinematics and road topology, embeds nested regional-neighborhood-local grids in a Poincar\'e ball via gated HST to combat local sparsity, and enforces multi-scale HMPC against Dijkstra-generated route alternatives to separate competing local paths—all while keeping inference purely feed-forward and linear in sequence length.

\section{Problem Formulation and Preliminaries}\label{sec:preliminary}

Building on the research gaps identified above, this section establishes the aligned trajectory, road-network, and nested multi-scale grid representations used throughout the paper. We first formalize the data structures and the two downstream coordinate-estimation tasks and then review the Poincar\'e ball operations underlying our spatial hierarchy. Table~\ref{tab:notation} summarizes the core notation for reference.

\begin{table}[!t]
\centering
\caption{Summary of core notations used throughout this paper.}
\label{tab:notation}
\scriptsize
\setlength{\tabcolsep}{3.5pt}
\renewcommand{\arraystretch}{1.12}
\begin{tabularx}{\columnwidth}{>{\centering\arraybackslash}p{0.27\columnwidth}X}
\toprule
\textbf{Symbol} & \textbf{Description} \\
\midrule
$\mathcal{D}$ & Trajectory dataset containing individual traces $T_i$ \\
$T_i, p_{i,t}, \tau_{i,t}$ & Trajectory $i$, its $t$-th metric coordinate, and timestamp \\
$G=(R,E)$ & Directed road-segment graph with segments $R$ and legal edges $E$ \\
$\mathbf{r}_i, \mathsf{MM}$ & Point-aligned road-label sequence and map-matching operator \\
$\Omega, h, s_h$ & Shared spatial domain, scale level $h\in\{1,2,3\}$, and cell side length \\
$\mathcal{G}_i^h, \mathcal{G}_{i,\mathrm{obs}}^h$ & Full and observed-prefix level-$h$ grid-index sequences \\
$\mathcal{X}_i, \mathcal{X}_i^{\mathrm{obs}}$ & Full aligned trajectory sample and observed length-$o$ prefix \\
$T_i^{\mathrm{obs}}, T_i^{\mathrm{fut}}, H$ & Observed prefix, recorded future coordinates, and horizon \\
$\mathbf{e}_{i,t}^m, \mathbf{e}_r$ & Euclidean motion feature and graph-propagated road embedding \\
$\mathbf{x}_{i,t}, \mathbf{x}_i$ & Euclidean motion--road hidden state and final prefix state \\
$\mathbf{e}_{i,t}^h, \boldsymbol{\gamma}_{i,t}^h$ & Level-$h$ grid embedding and HST transmission gate \\
$\mathbf{s}_{i,t}^h, \mathbf{z}_i^h$ & Level-$h$ hyperbolic GRU state and aggregated trajectory state \\
$P_\phi^h, \mathbf{q}_{i,h}^{+}, \mathbf{q}_{i,h,k}^{-}$ & Level-$h$ target encoder, recorded future, and route-alternative target \\
$\mathbb{B}_\kappa^d, d_\kappa, \kappa$ & $d$-dimensional Poincar\'e ball, geodesic distance, and curvature ($\kappa=-1$) \\
$\exp_{\mathbf{o}}^\kappa, \log_{\mathbf{o}}^\kappa$ & Exponential and logarithmic maps at the origin $\mathbf{o}$ \\
$\tau, \lambda_{\mathrm{con}}$ & HMPC temperature and contrastive loss weight \\
$\mathcal{L}_{\mathrm{pred}}, \mathcal{L}_{\mathrm{con}}$ & Coordinate prediction Huber loss and multi-scale HMPC loss \\
\bottomrule
\end{tabularx}
\end{table}

\subsection{Problem Definitions and Task Formulation}

\begin{definition}[Raw trajectory]
  \label{def:raw_traj}
  \rm  A trajectory dataset $\mathcal{D}$ consists of trajectories $T_i$ = $(p_{i,1}, \ldots, p_{i,m_i})$, where each raw GPS point is projected onto a two-dimensional local metric coordinate $p_{i,t}$ =  $(x_{i,t},y_{i,t})$ $\in$ $\mathbb{R}^2$ paired with timestamp $\tau_{i,t}$. Accordingly, the coordinate sequence of $T_i$ forms an $m_i\times 2$ matrix with a matching length-$m_i$ timestamp sequence. Throughout the paper, index $i$ denotes a trajectory and index $t$ denotes a step along that trajectory.
\end{definition}

\begin{definition}[Map-matched road sequence]
    \label{def:road_seq}
    \rm Represent the urban road network as a directed graph $G$ = $(R,E)$, where $R$ denotes the set of road segments and $E\subseteq R\times R$ denotes legal directed transitions such that $(u,v)\in E$ indicates segment $v$ is directly reachable from segment $u$. Applying a connectivity-aware map-matching algorithm~\cite{yang2018fast} as preprocessing produces a point-aligned road-label sequence $\mathbf{r}_i$ = $\mathsf{MM}(T_i;G)$ = $(r_{i,1}, \ldots, r_{i,m_i})$, where $r_{i,t}\in R$ assigns one road-segment identity to each observation $p_{i,t}$. Collapsing consecutive duplicate entries in $\mathbf{r}_i$ yields a connected road path supporting road-constrained shortest-path search, while the uncollapsed sequence maintains strict step-by-step alignment with $T_i$.
\end{definition}

\begin{definition}[Nested multi-scale spatial grids]
    \label{def:spatial_scales}
    \rm Let $\Omega$ = $[x_{\min}, x_{\max}]$ $\times$ $[y_{\min},y_{\max}]$ denote the bounding domain spanned by all training coordinates. We partition $\Omega$ with three strictly nested square grids corresponding to the regional ($h=1$), neighborhood ($h=2$), and local ($h=3$) spatial scales, with cell side lengths $s_1 > s_2 > s_3$ configured as integer multiples so that every finer cell lies strictly inside a unique parent cell at scale $h-1$. Anchored at $(x_{\min},y_{\min})$, observation $p_{i,t}$ = $(x_{i,t}, y_{i,t})$ maps at scale $h$ to the integer cell index
\begin{equation}
g_{i,t}^{h}=\left(
\left\lfloor\frac{x_{i,t}-x_{\min}}{s_h}\right\rfloor,
\left\lfloor\frac{y_{i,t}-y_{\min}}{s_h}\right\rfloor
\right)\in\mathbb{Z}_{\geq 0}^{2}.
\label{eq:grid_mapping}
\end{equation}
Evaluating Eq.~\eqref{eq:grid_mapping} across all $m_i$ points generates three $m_i\times 2$ grid sequences $\mathcal{G}_i^h$ = $(g_{i,1}^h, \ldots, g_{i,m_i}^h)$ for $h\in\{1,2,3\}$. Combining coordinates, aligned roads, and nested grids defines an aligned trajectory sample $\mathcal{X}_i$ = $(T_i,\mathbf{r}_i,\{\mathcal{G}_i^h\}_{h=1}^{3})$, whose length-$o$ prefix is $\mathcal{X}_i^{\mathrm{obs}}$ = $(T_i^{\mathrm{obs}},\mathbf{r}_i^{\mathrm{obs}},\{\mathcal{G}_{i,\mathrm{obs}}^h\}_{h=1}^{3})$.
\end{definition}

Using the aligned representation $\mathcal{X}_i$, \modelname{} addresses two urban coordinate-estimation tasks.

In \textbf{future trajectory prediction}, a split position $o$ and horizon $H$ satisfying $o+H\leq m_i$ partition $T_i$ into an observed prefix and a recorded future suffix:
\begin{equation}
T_i^{\mathrm{obs}}=(p_{i,1},\ldots,p_{i,o}),\quad
T_i^{\mathrm{fut}}=(p_{i,o+1},\ldots,p_{i,o+H}).
\label{eq:prefix_suffix}
\end{equation}
Given only the observed prefix $\mathcal{X}_i^{\mathrm{obs}}$ and the road graph $G$, the goal is to learn a predictor $F_\theta$ outputting the next $H$ metric coordinates:
\begin{equation}
\widehat{T}_i^{\mathrm{fut}}=(\widehat{p}_{i,o+1},\ldots,\widehat{p}_{i,o+H})=F_\theta(\mathcal{X}_i^{\mathrm{obs}},G)\in\mathbb{R}^{H\times 2}.
\label{eq:prediction_mapping}
\end{equation}

In \textbf{masked trajectory recovery}, a subset of intermediate trajectory positions $\mathcal{M}_i\subset\{2,\ldots,m_i\}$ is hidden along with their road and grid labels, while the remaining visible points before and after the masked steps provide bidirectional context for reconstructing the missing coordinates. Both tasks rely on the same dual-geometry spatial-motion backbone, allowing us to assess the transferability of nested hyperbolic representations across extrapolation and interpolation regimes.

\subsection{Poincar\'e Ball Geometry}

Nested spatial grids naturally induce a rooted tree in which each regional cell branches into neighborhood cells, which further branch into local cells. Embedding a tree of branching factor $b$ and depth $L$ in Euclidean space requires dimensions growing polynomially with the number of leaves to prevent metric crowding, whereas hyperbolic space exhibits exponential surface-area and volume growth with geodesic radius, permitting arbitrarily low-distortion tree embeddings in compact dimensions~\cite{nickel2017poincare,sala2018tradeoffs}.

Following established hyperbolic neural network formulations~\cite{nickel2017poincare,ganea2018hyperbolic}, we instantiate our spatial hierarchy on the $d$-dimensional Poincar\'e ball of constant negative curvature $\kappa < 0$, defined as $\mathbb{B}_\kappa^d$ = $\{\mathbf{z}\in\mathbb{R}^d:\|\mathbf{z}\|^2<-1/\kappa\}$.
We fix a shared curvature $\kappa$ = -1 across all three spatial scales so that cross-scale states inhabit a unified metric manifold. The induced Riemannian geodesic distance between two points $\mathbf{u},\mathbf{v}\in\mathbb{B}_\kappa^d$ is
\begin{equation}
d_\kappa(\mathbf{u},\mathbf{v})=\tfrac{1}{\sqrt{|\kappa|}}
\operatorname{arcosh}\!\left(
1-\tfrac{2\kappa\|\mathbf{u}-\mathbf{v}\|^2}
{(1+\kappa\|\mathbf{u}\|^2)(1+\kappa\|\mathbf{v}\|^2)}
\right).
\label{eq:poincare_distance}
\end{equation}

To interface cleanly between Euclidean tangent features and hyperbolic manifold states, we employ the exponential map $\exp_{\mathbf{o}}^\kappa:\mathcal{T}_{\mathbf{o}}\mathbb{B}_\kappa^d\to\mathbb{B}_\kappa^d$ and logarithmic map $\log_{\mathbf{o}}^\kappa:\mathbb{B}_\kappa^d\to\mathcal{T}_{\mathbf{o}}\mathbb{B}_\kappa^d$ centered at the origin $\mathbf{o} $ = $\mathbf{0}$~\cite{ganea2018hyperbolic}:
\begin{align}
\exp_{\mathbf{o}}^\kappa(\mathbf{v})&=
\tanh(\sqrt{|\kappa|}\|\mathbf{v}\|)
\frac{\mathbf{v}}{\sqrt{|\kappa|}\|\mathbf{v}\|},
\label{eq:exp_map}\\
\log_{\mathbf{o}}^\kappa(\mathbf{z})&=
\operatorname{artanh}(\sqrt{|\kappa|}\|\mathbf{z}\|)
\frac{\mathbf{z}}{\sqrt{|\kappa|}\|\mathbf{z}\|},
\label{eq:log_map}
\end{align}
with both maps extended continuously at zero ($\exp_{\mathbf{o}}^\kappa(\mathbf{0})$ = $\log_{\mathbf{o}}^\kappa(\mathbf{0})$ = $\mathbf{0}$).
These bijective origin maps allow \modelname{} to process continuous kinematics in Euclidean space and hierarchical spatial containment in $\mathbb{B}_\kappa^d$ while decoding final coordinates back in metric $\mathbb{R}^2$.

\section{Methodology}\label{sec:framework}

Having established the aligned multi-scale formulation and hyperbolic operators, we now present the complete \modelname{} framework. We first introduce the overall dual-geometry architecture and Euclidean motion-road encoder. We then describe the gated Hierarchical Scale Transmission (HST) encoder and training-only Hyperbolic Multi-Scale Predictive Contrast (HMPC) objective. Finally, we detail coordinate decoding, joint optimization, the algorithmic workflow, and computational complexity.

\begin{figure*}[!t]
\centering
\includegraphics[width=\textwidth]{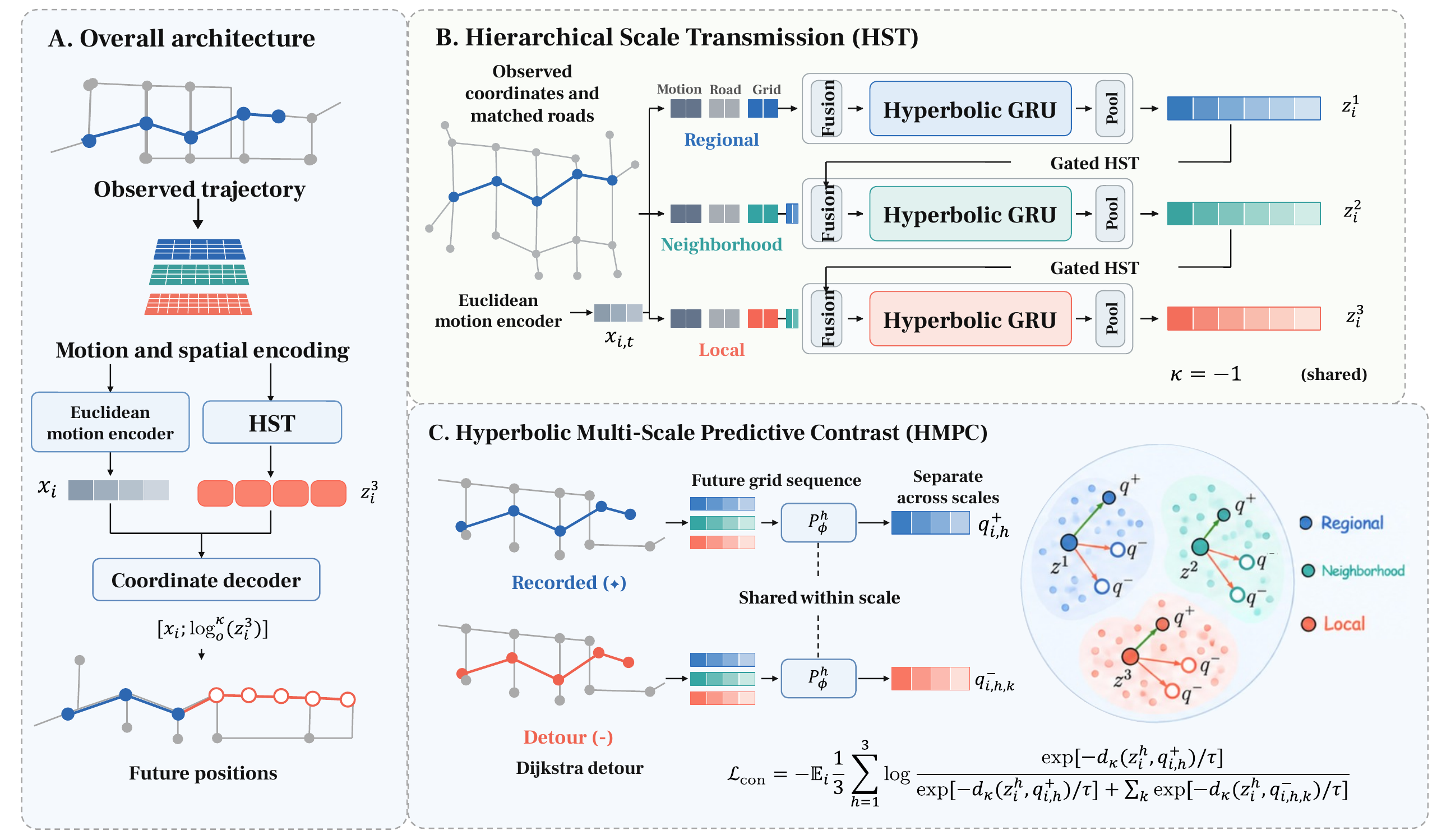}
\caption{Overview of the \modelname{} architecture. (a) Dual-geometry trajectory-prediction pipeline separating Euclidean motion-road encoding from hyperbolic multi-scale spatial encoding before tangent-space coordinate decoding. (b) Gated regional-to-local HST over a shared Poincar\'e ball ($\kappa$ = -1). (c) Training-only Hyperbolic HMPC pulling observed states toward recorded continuations and repelling road-constrained Dijkstra route alternatives across all three spatial scales.}
\label{fig:framework}
\end{figure*}

\subsection{Architectural Overview and Euclidean Motion-Road Encoding}

Fig.~\ref{fig:framework} illustrates the end-to-end architecture of \modelname{}. Rather than forcing continuous kinematics and discrete nested grids into a single flat embedding space, \modelname{} decouples representation learning along geometric lines (Fig.~\ref{fig:framework}(a)).
First, a Euclidean backbone encodes fine-grained displacements, elapsed time intervals, and road-graph topology into stepwise motion—road states $\mathbf{x}_{i,t}$. Second, HST (Fig.~\ref{fig:framework}(b)) sequentially encodes the regional ($h=1$), neighborhood ($h=2$), and local ($h=3$) grid sequences inside $\mathbb{B}_\kappa^d$, using learned gates to cascade parent trajectory states and aligned parent-cell embeddings downward into finer scales. Third, during training only, HMPC (Fig.~\ref{fig:framework}(c)) contrasts each observed hyperbolic state $\mathbf{z}_i^h$ against its recorded future continuation $\mathbf{q}_{i,h}^+$ and feasible road-constrained route alternatives $\{\mathbf{q}_{i,h,k}^-\}$ at every scale $h\in\{1,2,3\}$. Finally, a Euclidean coordinate decoder combines the prefix motion state $\mathbf{x}_i$ with the tangent-mapped local spatial state $\log_{\mathbf{o}}^\kappa(\mathbf{z}_i^3)$ to predict future metric coordinates $\widehat{T}_i^{\mathrm{fut}}$.

Because instantaneous velocity, heading changes, and temporal gaps vary smoothly in metric coordinates, we encode continuous motion and road connectivity strictly in Euclidean space. For each step $t\in\{1,\ldots,o\}$ of trajectory $i$ (setting $\Delta p_{i,1}$ = $\mathbf{0}$ and $\Delta\tau_{i,1}=0$), local displacement and elapsed time are computed as
\begin{equation}
\Delta p_{i,t} = p_{i,t}-p_{i,t-1},\qquad \Delta\tau_{i,t} = \tau_{i,t}-\tau_{i,t-1}.
\label{eq:motion_displacement}
\end{equation}

A Multilayer Perceptron (MLP) projects these continuous kinematic signals into a motion embedding $\mathbf{e}_{i,t}^m$, while a Graph Neural Network (GNN)~\cite{kipf2016gcn} propagates learnable road-segment embeddings over the directed road graph $G$ = $(R,E)$ to capture topological connectivity:
\begin{align}
\mathbf{e}_{i,t}^{m}&=\operatorname{MLP}_m([\Delta p_{i,t};\,\Delta\tau_{i,t}]),
\label{eq:motion_features}\\
[\mathbf{e}_r]_{r\in R}&=\operatorname{GNN}([\operatorname{Emb}_r(r)]_{r\in R},G).
\label{eq:road_encoding}
\end{align}
Here $[\cdot\,;\,\cdot]$ denotes vector concatenation and $\operatorname{Emb}_r$ is a learnable road-identity lookup table. A Euclidean GRU ($\operatorname{GRU}_E$)~\cite{cho2014gru} then integrates step-wise motion features with the point-aligned graph road embedding $\mathbf{e}_{r_{i,t}}$ across the observed prefix:
\begin{equation}
\mathbf{x}_{i,t}=\operatorname{GRU}_E([\mathbf{e}_{i,t}^{m};\,\mathbf{e}_{r_{i,t}}],\mathbf{x}_{i,t-1}),
\qquad \mathbf{x}_i=\mathbf{x}_{i,o}.
\label{eq:motion_encoding}
\end{equation}
The resulting trajectory states $\{\mathbf{x}_{i,t}\}_{t=1}^{o}$ preserve continuous Euclidean dynamics and road-topology constraints, providing a shared motion foundation that conditions every spatial scale inside HST.

\subsection{Hyperbolic Spatial Hierarchy Encoding via HST}

To exploit parent-child containment across uneven urban observations, HST encodes the three nested spatial grids sequentially from coarse to fine inside the Poincar\'e ball $\mathbb{B}_\kappa^d$ ($\kappa=-1$).
At each level $h\in\{1,2,3\}$, every grid cell index $g_{i,t}^h$ retrieves a shared learnable cell embedding.
\begin{equation}
\mathbf{e}_{i,t}^h=\operatorname{Emb}_g^h(g_{i,t}^h),\qquad h\in\{1,2,3\}.
\label{eq:grid_embed}
\end{equation}
Because the three grids are strictly nested (Definition~\ref{def:spatial_scales}), the aligned embedding $\mathbf{e}_{i,t}^{h-1}$ at step $t$ identifies the exact parent cell containing $g_{i,t}^h$ at the next coarser resolution. At the coarsest regional level ($h=1$), which pools dense macroscopic trajectories, HST fuses the regional cell embedding with the Euclidean motion state, maps the tangent vector onto $\mathbb{B}_\kappa^d$ via Eq.~\eqref{eq:exp_map}, and updates a Hyperbolic Gated Recurrent Unit ($\operatorname{HGRU}_\kappa^1$)~\cite{ganea2018hyperbolic,shimizu2021hyperbolic}:
\begin{align}
\mathbf{u}_{i,t}^{1}&=\mathbf{W}_1[\mathbf{e}_{i,t}^{1};\,\mathbf{x}_{i,t}]+\mathbf{b}_1,
\label{eq:reg_input}\\
\mathbf{s}_{i,t}^{1}&=\operatorname{HGRU}_\kappa^{1}
(\exp_{\mathbf{o}}^\kappa(\mathbf{u}_{i,t}^{1}),\mathbf{s}_{i,t-1}^{1}).
\label{eq:reg_hgru}
\end{align}
Here $\operatorname{HGRU}_\kappa^h$ executes gated recurrent updates in the origin tangent space and projects states back onto $\mathbb{B}_\kappa^d$~\cite{shimizu2021hyperbolic}.

To summarize the prefix trajectory at any scale $h\in\{1,2,3\}$ without leaving the manifold geometry, HST aggregates the step-wise hyperbolic states via origin tangent-space averaging followed by a linear projection and exponential map back to $\mathbb{B}_\kappa^d$:
\begin{equation}
\mathbf{z}_i^h=\exp_{\mathbf{o}}^\kappa\!\left(
\mathbf{W}_o^h\frac{1}{o}\sum_{t=1}^{o}
\log_{\mathbf{o}}^\kappa(\mathbf{s}_{i,t}^h)\right).
\label{eq:seq_agg}
\end{equation}
At the regional scale, $\mathbf{z}_i^1$ captures a dense, low-variance summary of the trajectory's macroscopic corridor.

However, at the finer neighborhood ($h$ = 2) and local ($h$ = 3) scales, many cells have very few observations sparsity. Directly adding a coarse parent representation to every child step would blur route-specific local maneuvers along well-observed streets. HST resolves this tension through selective gated parent-to-child transmission.
For $h\in\{2,3\}$, HST first concatenates the current cell embedding, its aligned parent cell embedding, the step-wise motion state, and the tangent-mapped parent trajectory summary $\log_{\mathbf{o}}^\kappa(\mathbf{z}_i^{h-1})$:
\begin{equation}
\mathbf{a}_{i,t}^h=
[\mathbf{e}_{i,t}^h;\,\mathbf{e}_{i,t}^{h-1};\,\mathbf{x}_{i,t};\,
\log_{\mathbf{o}}^\kappa(\mathbf{z}_i^{h-1})].
\label{eq:hst_context}
\end{equation}
A learned sigmoid gate $\boldsymbol{\gamma}_{i,t}^h\in(0,1)^d$ then regulates how strongly parent trajectory context modulates the current step:
\begin{equation}
\boldsymbol{\gamma}_{i,t}^h=
\sigma(\mathbf{W}_\gamma^h\mathbf{a}_{i,t}^h+\mathbf{b}_\gamma^h).
\label{eq:hst_gate}
\end{equation}
Using this gate, HST constructs the finer-level tangent input $\mathbf{u}_{i,t}^h$ and updates the level-$h$ hyperbolic recurrent unit:
\begin{equation}
\begin{aligned}
\mathbf{u}_{i,t}^h={}&\mathbf{W}_h[\mathbf{e}_{i,t}^h;\,\mathbf{e}_{i,t}^{h-1};\,\mathbf{x}_{i,t}]\\
&+\boldsymbol{\gamma}_{i,t}^h\odot\mathbf{W}_p^h
\log_{\mathbf{o}}^\kappa(\mathbf{z}_i^{h-1})+\mathbf{b}_h,
\end{aligned}
\label{eq:hst_input}
\end{equation}
\begin{equation}
\mathbf{s}_{i,t}^h=\operatorname{HGRU}_\kappa^h
(\exp_{\mathbf{o}}^\kappa(\mathbf{u}_{i,t}^h),\mathbf{s}_{i,t-1}^h),
\label{eq:hst_hgru}
\end{equation}
where $\odot$ denotes element-wise multiplication.
Applying Eq.~\eqref{eq:seq_agg} then produces $\mathbf{z}_i^2$ (conditioned on $\mathbf{z}_i^1$) and finally $\mathbf{z}_i^3$ (conditioned on $\mathbf{z}_i^2$).
Mechanistically, the aligned parent embedding $\mathbf{e}_{i,t}^{h-1}$ anchors spatial containment at every time step, while the gated parent state $\boldsymbol{\gamma}_{i,t}^h\odot\mathbf{W}_p^h\log_{\mathbf{o}}^\kappa(\mathbf{z}_i^{h-1})$ acts as an adaptive Bayesian prior: when local cell $\mathbf{e}_{i,t}^h$ is sparsely observed, the gate opens to inherit dense parent motion semantics, whereas on heavily visited arterials it suppresses redundant coarse context to retain sharp street-level fidelity.

\subsection{Hyperbolic Multi-Scale Predictive Contrast}

While HST stabilizes sparse local representations via top-down transmission, coordinate regression alone cannot prevent the representations of trajectories that share a regional corridor from collapsing together before they split onto different local roads. HMPC provides direct cross-scale discriminative supervision during training by aligning each observed hyperbolic state $\mathbf{z}_i^h$ with its recorded future continuation and road-feasible alternative routes.

For each scale $h\in\{1,2,3\}$, HMPC encodes the recorded future grid sequence $(g_{i,o+1}^h$, $\ldots$, $g_{i,o+H}^h)$ into a positive hyperbolic target using a scale-specific future target encoder $P_\phi^h$ (a single-layer GRU with a linear projection of its final hidden state):
\begin{equation}
\mathbf{q}_{i,h}^{+}=\exp_{\mathbf{o}}^\kappa\!\left(
P_\phi^h\!\left([\operatorname{Emb}_g^h(g_{i,t}^h)]_{t=o+1}^{o+H}\right)\right).
\label{eq:future_grid_target}
\end{equation}
Notice that $P_\phi^h$ shares the grid lookup table $\operatorname{Emb}_g^h$ with HST within scale $h$, whereas its recurrent weights are separate across scales to respect scale-specific transition granularity.

Constructing informative negatives is critical because random in-batch trajectories typically traverse unrelated parts of the city and provide trivial contrast.
Instead, HMPC builds physically plausible hard negatives directly on the road network $G$.
Given the collapsed map-matched road path of the recorded continuation $T_i^{\mathrm{fut}}$, we locate decision junctions that admit at least one alternative legal outgoing edge in $E$.
By temporarily inflating the traversal cost of the recorded outgoing edge and running Dijkstra shortest-path search~\cite{dijkstra1959note} between the same starting and ending road segments, we generate candidate alternative paths that share the trajectory's broad origin--destination corridor while differing along intermediate streets.
To ensure realistic, nondegenerate hard negatives, we retain only candidate paths that contain no repeated-road cycles, have path-length and estimated-travel-time ratios within $[0.8, 1.5]$ relative to the recorded continuation, and share at most $85\%$ of their road segments with the recorded path.
After deduplication, we retain up to $K=2$ lowest-cost valid route alternatives per trajectory.
Each accepted alternative $k$ is resampled at the cumulative-distance fractions of $T_i^{\mathrm{fut}}$ to obtain $H$ metric sample points, mapped via Eq.~\eqref{eq:grid_mapping} to level-$h$ grids $g_{i,k,t}^{h,\mathrm{alt}}$, and encoded with the exact same scale-$h$ target encoder $P_\phi^h$:
\begin{equation}
\mathbf{q}_{i,h,k}^{-}=\exp_{\mathbf{o}}^\kappa\!\left(
P_\phi^h\!\left([\operatorname{Emb}_g^h(g_{i,k,t}^{h,\mathrm{alt}})]_{t=1}^{H}\right)\right).
\label{eq:alt_grid_target}
\end{equation}

Using the Poincar\'e geodesic distance $d_\kappa$ from Eq.~\eqref{eq:poincare_distance} and temperature $\tau>0$, we define the hyperbolic similarity kernel
\begin{equation}
s_\kappa(\mathbf{a},\mathbf{b})=\exp\!\left[-d_\kappa(\mathbf{a},\mathbf{b})/\tau\right].
\label{eq:hmpc_similarity}
\end{equation}

Following the InfoNCE predictive coding formulation~\cite{oord2018cpc}, HMPC averages hyperbolic contrastive log-likelihood across all three spatial scales over training trajectories admitting at least one valid route alternative:
\begin{equation}
\begin{aligned}
\mathcal{L}_{\mathrm{con}}={}&-\mathbb{E}_i\frac{1}{3}\sum_{h=1}^{3}\\
&\log\frac{s_\kappa(\mathbf{z}_i^h,\mathbf{q}_{i,h}^{+})}
{s_\kappa(\mathbf{z}_i^h,\mathbf{q}_{i,h}^{+})
+\sum_{k}s_\kappa(\mathbf{z}_i^h,\mathbf{q}_{i,h,k}^{-})}.
\end{aligned}
\label{eq:hmpc}
\end{equation}

Evaluating Eq.~\eqref{eq:hmpc} simultaneously at $h=1,2,3$ shapes the Poincar\'e ball geometry globally and locally: regional states remain anchored near shared corridor structure, while neighborhood and local states exploit the exponentially expanding outer volume of $\mathbb{B}_\kappa^d$ to push competing road-network alternatives cleanly apart without creating the geometric crowding conflict observed in flat Euclidean space.

\subsection{Decoding, Joint Optimization, and Complexity Analysis}
\label{sec:coordinate_decoding}

Because output positions are metric coordinates in $\mathbb{R}^2$, \modelname{} decodes future predictions in Euclidean space by mapping the local hyperbolic state $\mathbf{z}_i^3$---which aggregates gated context from all three scales---back to the origin tangent space via Eq.~\eqref{eq:log_map} and fusing it with the Euclidean motion state $\mathbf{x}_i$:
\begin{equation}
\widehat{T}_i^{\mathrm{fut}}=\operatorname{reshape}_{H\times 2}
\!\left(\operatorname{MLP}_D([\mathbf{x}_i;\,\log_{\mathbf{o}}^\kappa(\mathbf{z}_i^3)])\right).
\label{eq:coord_decoder}
\end{equation}
To resist GPS outlier jitter while preserving precise linear gradients near zero error, we supervise coordinate regression with the Huber (Smooth-L1) loss~\cite{huber1964robust}:
\begin{equation}
\mathcal{L}_{\mathrm{pred}}=\mathbb{E}_i\frac{1}{H}
\sum_{t=o+1}^{o+H}\sum_{j=1}^{2}
\operatorname{Huber}(\widehat{p}_{i,t,j}-p_{i,t,j}).
\label{eq:pred_loss}
\end{equation}
For masked trajectory recovery, the same Euclidean motion-road encoder and hyperbolic HST hierarchy process the visible trajectory points while withholding the masked coordinates and their road and grid labels.
A lightweight residual recovery head then predicts coordinate corrections that are added to linear interpolation between neighboring visible anchors and is trained with the Huber loss over the masked indices $\mathcal{M}_i$.

For future trajectory prediction, \modelname{} jointly minimizes coordinate prediction error and hyperbolic multi-scale predictive contrast:
\begin{equation}
\mathcal{L}=\mathcal{L}_{\mathrm{pred}}+\lambda_{\mathrm{con}}\mathcal{L}_{\mathrm{con}},
\label{eq:total_loss}
\end{equation}
where $\lambda_{\mathrm{con}}\geq 0$ balances geometric regression against cross-scale route discrimination.
Every trajectory in a mini-batch contributes to $\mathcal{L}_{\mathrm{pred}}$, whereas $\mathcal{L}_{\mathrm{con}}$ is averaged over trajectories possessing valid route alternatives (if no sample in a batch has a valid alternative, the update reduces cleanly to $\mathcal{L}_{\mathrm{pred}}$).
Crucially, gradients from $\mathcal{L}_{\mathrm{pred}}$ flow through $\mathbf{z}_i^3$ and the HST gates, while $\mathcal{L}_{\mathrm{con}}$ directly supervises all three scale states $\{\mathbf{z}_i^1,\mathbf{z}_i^2,\mathbf{z}_i^3\}$ and their target encoders $\{P_\phi^h\}$.

\begin{algorithm}[!t]
\small
\caption{Training and inference workflow of \modelname{}}
\label{alg:h2mtp}
\begin{algorithmic}[1]
\REQUIRE Aligned dataset $\mathcal{D}_{\mathrm{train}}$, road graph $G=(R,E)$, three-scale grids $\{s_h\}_{h=1}^3$, horizon $H$, curvature $\kappa=-1$, temperature $\tau$, weight $\lambda_{\mathrm{con}}$;
\ENSURE Trained predictor parameters $\theta$;
\STATE Precompute road embeddings $[\mathbf{e}_r]_{r\in R}$ via GNN on $G$ using Eq.~\eqref{eq:road_encoding};
\FOR{each training batch $\mathcal{B}\subset\mathcal{D}_{\mathrm{train}}$}
    \STATE Compute displacements $\Delta p_{i,t}$, intervals $\Delta\tau_{i,t}$, and motion features $\mathbf{e}_{i,t}^m$ using Eqs.~\eqref{eq:motion_displacement}--\eqref{eq:motion_features};
    \STATE Encode Euclidean motion--road states $\mathbf{x}_{i,t}$ and $\mathbf{x}_i$ via $\operatorname{GRU}_E$ using Eq.~\eqref{eq:motion_encoding};
    \FOR{$h=1,2,3$ in regional-to-local order}
        \STATE Retrieve level-$h$ grid embeddings $\mathbf{e}_{i,t}^h$ using Eq.~\eqref{eq:grid_embed};
        \IF{$h=1$}
            \STATE Compute regional hyperbolic states $\mathbf{s}_{i,t}^1$ using Eqs.~\eqref{eq:reg_input}--\eqref{eq:reg_hgru};
        \ELSE
            \STATE Compute transmission gate $\boldsymbol{\gamma}_{i,t}^h$ and gated input $\mathbf{u}_{i,t}^h$ from $\mathbf{e}_{i,t}^{h-1}$ and $\log_{\mathbf{o}}^\kappa(\mathbf{z}_i^{h-1})$ using Eqs.~\eqref{eq:hst_context}--\eqref{eq:hst_input};
            \STATE Update level-$h$ hyperbolic states $\mathbf{s}_{i,t}^h$ via $\operatorname{HGRU}_\kappa^h$ using Eq.~\eqref{eq:hst_hgru};
        \ENDIF
        \STATE Aggregate prefix trajectory state $\mathbf{z}_i^h\in\mathbb{B}_\kappa^d$ using Eq.~\eqref{eq:seq_agg};
    \ENDFOR
    \STATE Decode future coordinates $\widehat{T}_i^{\mathrm{fut}}$ and evaluate $\mathcal{L}_{\mathrm{pred}}$ using Eqs.~\eqref{eq:coord_decoder}--\eqref{eq:pred_loss};
    \STATE Extract recorded future grids and up to $K=2$ valid Dijkstra route alternatives on $G$;
    \STATE Encode positive targets $\mathbf{q}_{i,h}^+$ and negative targets $\mathbf{q}_{i,h,k}^-$ for $h\in\{1,2,3\}$ using Eqs.~\eqref{eq:future_grid_target}--\eqref{eq:alt_grid_target};
    \STATE Compute multi-scale hyperbolic contrast loss $\mathcal{L}_{\mathrm{con}}$ using Eqs.~\eqref{eq:hmpc_similarity}--\eqref{eq:hmpc};
    \STATE Update parameters $\theta$ by minimizing $\mathcal{L}=\mathcal{L}_{\mathrm{pred}}+\lambda_{\mathrm{con}}\mathcal{L}_{\mathrm{con}}$ in Eq.~\eqref{eq:total_loss};
\ENDFOR
\STATE \textbf{Inference:} Execute lines 3--14 on observed prefix $\mathcal{X}_i^{\mathrm{obs}}$ and output $\widehat{T}_i^{\mathrm{fut}}$ via Eq.~\eqref{eq:coord_decoder} (omitting lines 16--19);
\end{algorithmic}
\end{algorithm}

Algorithm~\ref{alg:h2mtp} summarizes the complete optimization and deployment procedure. Let $o$ denote the observed prefix length, $H$ the prediction horizon, and $d$ the latent state dimension. With dense $d\times d$ recurrent projections, the Euclidean motion encoder and the three sequential HST hyperbolic encoders together require $O(od^2)$ operations per trajectory, including gated parent transmission and tangent-space aggregation (all origin exponential/logarithmic maps are $O(d)$ element-wise vector operations). During training, encoding one recorded continuation and at most $K=2$ alternative routes across three scales adds $O(Hd^2)$ operations, while pairwise Poincar\'e distances cost $O(d)$ per target. Offline route-alternative generation via binary-heap Dijkstra search over $C$ candidate junctions costs $O(C(|E|+|R|)\log|R|)$ once during dataset preprocessing and is never executed during neural optimization or online deployment.
Consequently, online test-time inference runs strictly in $O(od^2 + Hd)$ complexity---linear in observation length $o$ rather than quadratic $O(o^2 d)$ like self-attention backbones---and carries \textbf{zero} runtime or memory overhead from HMPC or Dijkstra search.

\section{Experiments} \label{sec:experiment}

To thoroughly validate \modelname{}, we evaluate its accuracy, geometric soundness, mechanism behavior, and computational efficiency across six real-world urban trajectory datasets and two distinct coordinate-estimation tasks. We first specify the experimental settings, and then present the main prediction and recovery results. We analyze fine-grained component ablations, audit Dijkstra route-alternative geometry and road-level rollouts, and quantify computational overhead.

\subsection{Experimental Settings}

\textbf{Datasets.} Our evaluation spans six real-world trajectory datasets exhibiting diverse geographic coverage, road-network structures, sampling intervals, and travel modes. WorldTrace, Chengdu, Xi'an, GeoLife, and Porto follow the standardized benchmark organization of UniTraj~\cite{zhu2025unitraj}: WorldTrace comprises global motor-vehicle traces uploaded to OpenStreetMap (OSM)\footnote{\url{https://www.openstreetmap.org/}}, Chengdu and Xi'an record high-frequency Chinese urban taxi fleets, Porto captures European urban taxi trips, and GeoLife contains multi-modal human mobility spanning walking, cycling, and driving.
To evaluate cross-city generalization further, we include Rome Taxi GPS traces\footnote{\url{https://crawdad.org/roma/taxi/20140717/}}, segmented into continuous trips with strictly trajectory-disjoint training and test splits. Underlying road networks are extracted from an OSM snapshot dated January 15, 2026, and GPS traces are map-matched via fast hidden Markov map matching~\cite{yang2018fast}. All geographic coordinates are projected onto local metric Cartesian systems prior to grid assignment and distance evaluation. Table~\ref{tab:dataset_statistics} details the preprocessed split sizes, sampling intervals, mean sequence lengths, and nested three-scale cell side lengths $(s_3,s_2,s_1)$ for each dataset.

\begin{table*}[!t]
\centering
\caption{Dataset statistics and nested three-scale grid side lengths after preprocessing.}
\label{tab:dataset_statistics}
\scriptsize
\setlength{\tabcolsep}{4pt}
\renewcommand{\arraystretch}{1.12}
\begin{tabular*}{\textwidth}{@{\extracolsep{\fill}}lrrrrrrr@{}}
\toprule
\textbf{Dataset} & \textbf{Training} & \textbf{Test} & \textbf{Sampling Interval} & \textbf{Mean Points} & \textbf{Local $s_3$ (m)} & \textbf{Neighborhood $s_2$ (m)} & \textbf{Regional $s_1$ (m)} \\
\midrule
WorldTrace & 8,400  & 1,800 & 5 s  & 48 & 50  & 150 & 450 \\
Chengdu    & 21,000 & 4,500 & 3 s  & 64 & 40  & 120 & 360 \\
Xi'an      & 7,000  & 1,500 & 5 s  & 56 & 50  & 150 & 450 \\
GeoLife    & 12,600 & 2,700 & 5 s  & 60 & 80  & 240 & 720 \\
Porto      & 7,000  & 1,500 & 15 s & 52 & 100 & 300 & 900 \\
Rome Taxi  & 10,500 & 2,250 & 15 s & 58 & 80  & 240 & 720 \\
\bottomrule
\end{tabular*}
\end{table*}

\textbf{Task protocols and evaluation metrics.}
For future trajectory prediction, models observe the immediately preceding $o=32$ GPS points (together with timestamps and matched roads) and predict the next $H=5$ metric locations, corresponding to physical forecasting horizons of 15--75 seconds across the six sampling intervals in Table~\ref{tab:dataset_statistics}.
Training windows advance with a stride of five points, while test evaluation uses the final non-overlapping window per held-out trajectory segment.
For trajectory $i$ and future offset $s\in\{1,\ldots,H\}$, let $\varepsilon_{i,s}=\|\widehat{p}_{i,o+s}-p_{i,o+s}\|_2$ denote the Euclidean displacement error in meters.
We evaluate four standard metrics (lower is better): Final Displacement Error (FDE), averaging $\varepsilon_{i,H}$ across test trajectories; Miss Rate at 50~m (MR@50), measuring the percentage of test trajectories whose final error exceeds 50~m ($\varepsilon_{i,H}>50$~m); and coordinate-wise Mean Absolute Error (MAE) and Root Mean Square Error (RMSE) computed across both metric axes over all $H$ predicted positions.

For masked trajectory recovery, we follow the UniTraj protocol on Chengdu, Xi'an, and Porto, hiding 50\% of valid intermediate points via a predefined trajectory-level mask $\mathcal{M}_i$ while retaining the initial point as coordinate origin. Visible anchors appear both before and after masked indices, testing bidirectional reconstruction rather than extrapolation. Recovery quality is measured over masked positions $\mathcal{M}_i$ using Average Displacement Error (ADE, averaging $\varepsilon_{i,t}$ over $t\in\mathcal{M}_i$), recovery MR@50 (percentage of masked points with $\varepsilon_{i,t}>50$~m), MAE, and RMSE. All models are evaluated under identical splits, inputs, and fixed random seeds for reproducible comparison.

\textbf{Baselines.}
We benchmark \modelname{} against six representative methods spanning three architectural families under identical inputs, splits, and prediction horizons:
(1) \textbf{Linear} extrapolation~\cite{zhu2025unitraj}, a kinematic baseline projecting constant recent velocity without learned parameters,
(2) \textbf{Recurrent models}, including \textbf{DHTR}~\cite{wang2020dhtr} (deep recurrent trajectory modeling with fine-grained calibration) and \textbf{DeepMove}~\cite{feng2018deepmove} (attentional recurrent mobility modeling), and
(3) \textbf{Transformer and foundation-model architectures}, including vanilla \textbf{Transformer}~\cite{vaswani2017attention}, \textbf{TrajBERT}~\cite{si2023trajbert} (BERT-based spatiotemporal trajectory modeling), and \textbf{TrajFM}~\cite{lin2024trajfm} (vehicle trajectory foundation architecture).
All baselines follow their official public implementations and receive identical observed coordinate, timestamp, and road-segment histories.

\textbf{Implementation details.}
Across all datasets, \modelname{} fixes Poincar\'e curvature at $\kappa=-1$, temperature at $\tau=0.20$, weight decay at $10^{-5}$, and up to $K=2$ Dijkstra route alternatives per trajectory. For prediction, WorldTrace and GeoLife use state dimension $d=256$, batch sizes 256 and 512, learning rate $10^{-3}$, and $\lambda_{\mathrm{con}}=0.50$. Chengdu uses $d=512$, batch size 128, learning rate $7\times 10^{-4}$, and $\lambda_{\mathrm{con}}=0.50$. Xi'an, Porto, and Rome Taxi use $d=256$, batch size 256, learning rate $10^{-3}$, and $\lambda_{\mathrm{con}}=0.02$. Masked trajectory recovery uses $d=128$, batch size 256, and learning rate $10^{-3}$. All learned models are optimized with AdamW~\cite{loshchilov2019decoupled} for up to 150 epochs with gradient clipping at 5.0 using PyTorch 2.2.1 and CUDA 12.1 on NVIDIA RTX 4090 Graphics Processing Units (GPUs).

\subsection{Main Results: Future Prediction and Trajectory Recovery}

\begin{table*}[!t]
\centering
\caption{Future trajectory prediction across six urban datasets. FDE, MAE, and RMSE are in meters, and MR@50 is in percent. \textbf{Bold} indicates best, \underline{Underline} indicates second-best, and shaded rows highlight \modelname{}. Lower is better.}
\label{tab:cross_region}
\scriptsize
\setlength{\tabcolsep}{1.0pt}
\renewcommand{\arraystretch}{1.12}
\begin{tabularx}{\textwidth}{@{}l*{12}{>{\centering\arraybackslash}X}@{}}
\toprule
\multirow{2}{*}{\textbf{Model}} & \multicolumn{4}{c}{\textbf{WorldTrace}} & \multicolumn{4}{c}{\textbf{Chengdu}} & \multicolumn{4}{c}{\textbf{GeoLife}} \\
\cmidrule(lr){2-5}\cmidrule(lr){6-9}\cmidrule(lr){10-13}
& \textbf{FDE} & \textbf{MR@50} & \textbf{MAE} & \textbf{RMSE} & \textbf{FDE} & \textbf{MR@50} & \textbf{MAE} & \textbf{RMSE} & \textbf{FDE} & \textbf{MR@50} & \textbf{MAE} & \textbf{RMSE} \\
\midrule
Linear & 88.83 & 60.40 & 31.12 & 53.02 & 58.90 & 48.11 & 21.17 & 34.84 & 120.20 & 32.20 & 42.34 & 176.67 \\
\midrule
DHTR & 41.92 & 30.23 & 13.93 & 25.76 & 42.76 & 30.76 & 14.89 & 28.44 & 99.93 & 23.93 & \underline{33.66} & \underline{148.01} \\
Transformer & 46.01 & 35.37 & 15.83 & 27.06 & 43.25 & 30.83 & 15.29 & 27.25 & \underline{99.72} & \textbf{23.63} & 34.22 & 156.93 \\
DeepMove & \underline{39.39} & \underline{27.22} & \underline{12.83} & \underline{23.24} & \underline{42.60} & 30.67 & \underline{14.84} & \underline{26.86} & 102.19 & \underline{23.70} & 35.30 & 162.31 \\
TrajBERT & 40.50 & 29.08 & 13.87 & 26.29 & 42.61 & \underline{30.23} & 15.06 & 26.99 & 100.89 & 24.10 & 34.63 & 152.98 \\
TrajFM & 48.20 & 35.23 & 17.03 & 30.19 & 46.56 & 35.20 & 16.62 & 28.37 & 102.55 & 24.75 & 35.71 & 157.90 \\
\midrule
\rowcolor{h2mtpShade}
\textbf{\modelname{}} & \textbf{35.07} & \textbf{23.75} & \textbf{11.38} & \textbf{22.12} & \textbf{40.02} & \textbf{27.17} & \textbf{14.25} & \textbf{25.56} & \textbf{98.29} & 24.17 & \textbf{33.15} & \textbf{146.24} \\
\bottomrule
\end{tabularx}

\vspace{5pt}

\begin{tabularx}{\textwidth}{@{}l*{12}{>{\centering\arraybackslash}X}@{}}
\toprule
\multirow{2}{*}{\textbf{Model}} & \multicolumn{4}{c}{\textbf{Xi'an}} & \multicolumn{4}{c}{\textbf{Porto}} & \multicolumn{4}{c}{\textbf{Rome Taxi}} \\
\cmidrule(lr){2-5}\cmidrule(lr){6-9}\cmidrule(lr){10-13}
& \textbf{FDE} & \textbf{MR@50} & \textbf{MAE} & \textbf{RMSE} & \textbf{FDE} & \textbf{MR@50} & \textbf{MAE} & \textbf{RMSE} & \textbf{FDE} & \textbf{MR@50} & \textbf{MAE} & \textbf{RMSE} \\
\midrule
Linear & 684.87 & 98.19 & 260.91 & 397.08 & 458.86 & 95.42 & 180.04 & 278.41 & 370.21 & 89.35 & 140.09 & 230.18 \\
\midrule
DHTR & 349.40 & 87.91 & 121.57 & 213.69 & 222.82 & 85.56 & 98.40 & 156.71 & 303.34 & 89.20 & 113.39 & 185.90 \\
Transformer & 381.34 & 90.43 & 134.37 & 229.72 & 223.30 & 84.86 & 98.38 & 157.36 & 305.40 & 88.75 & 114.68 & 186.67 \\
DeepMove & \underline{324.18} & 86.16 & \underline{112.49} & \underline{203.89} & 220.76 & \underline{84.06} & \underline{97.18} & 155.76 & \underline{299.87} & \underline{88.22} & \underline{112.09} & \underline{183.59} \\
TrajBERT & 330.49 & \underline{83.21} & 113.89 & 210.93 & \underline{220.73} & 84.08 & 97.52 & \underline{155.66} & 301.32 & 88.48 & 112.84 & 185.43 \\
TrajFM & 336.29 & 87.08 & 117.49 & 213.05 & 228.51 & 85.62 & 101.41 & 161.09 & 306.98 & 88.60 & 115.19 & 189.49 \\
\midrule
\rowcolor{h2mtpShade}
\textbf{\modelname{}} & \textbf{264.48} & \textbf{68.66} & \textbf{87.88} & \textbf{183.26} & \textbf{213.61} & \textbf{81.54} & \textbf{94.07} & \textbf{153.34} & \textbf{294.22} & \textbf{88.05} & \textbf{110.31} & \textbf{179.92} \\
\bottomrule
\end{tabularx}
\end{table*}

\begin{table*}[!t]
\centering
\caption{Masked trajectory recovery with 50\% hidden points across three urban datasets. ADE, MAE, and RMSE are in meters, and MR@50 is in percent. \textbf{Bold} indicates best, \underline{Underline} indicates second-best, and shaded row highlights \modelname{}. Lower is better.}
\label{tab:recovery_benchmark}
\scriptsize
\setlength{\tabcolsep}{1.0pt}
\renewcommand{\arraystretch}{1.12}
\begin{tabularx}{\textwidth}{@{}l*{12}{>{\centering\arraybackslash}X}@{}}
\toprule
\multirow{2}{*}{\textbf{Model}} & \multicolumn{4}{c}{\textbf{Chengdu}} & \multicolumn{4}{c}{\textbf{Xi'an}} & \multicolumn{4}{c}{\textbf{Porto}} \\
\cmidrule(lr){2-5}\cmidrule(lr){6-9}\cmidrule(lr){10-13}
& \textbf{ADE} & \textbf{MR@50} & \textbf{MAE} & \textbf{RMSE} & \textbf{ADE} & \textbf{MR@50} & \textbf{MAE} & \textbf{RMSE} & \textbf{ADE} & \textbf{MR@50} & \textbf{MAE} & \textbf{RMSE} \\
\midrule
Linear & 24.65 & 14.36 & 15.48 & 28.99 & 130.28 & 70.10 & 77.44 & 139.50 & 119.05 & 61.74 & 75.06 & 145.29 \\
\midrule
DHTR & \underline{24.23} & 13.45 & \underline{15.23} & 28.46 & 111.82 & 65.52 & 67.42 & \underline{119.95} & \underline{113.86} & \underline{60.27} & \underline{71.80} & 137.84 \\
Transformer & 24.81 & 14.19 & 15.59 & 28.92 & 114.07 & 63.71 & 69.07 & 126.06 & 118.39 & 61.33 & 74.68 & 144.00 \\
DeepMove & 24.32 & \underline{13.25} & 15.30 & \underline{28.26} & 113.42 & 67.51 & 69.33 & 119.97 & 114.34 & 61.17 & 72.22 & \underline{135.50} \\
TrajBERT & 24.37 & 13.85 & 15.31 & 28.73 & \underline{109.64} & \underline{61.72} & \underline{65.99} & 123.16 & 117.45 & 60.94 & 74.05 & 143.72 \\
TrajFM & 24.72 & 14.35 & 15.53 & 28.99 & 114.42 & 65.67 & 68.78 & 123.53 & 119.27 & 61.77 & 75.21 & 145.30 \\
\midrule
\rowcolor{h2mtpShade}
\textbf{\modelname{}} & \textbf{22.82} & \textbf{12.29} & \textbf{14.35} & \textbf{27.48} & \textbf{101.37} & \textbf{59.67} & \textbf{61.26} & \textbf{112.18} & \textbf{109.12} & \textbf{58.91} & \textbf{68.80} & \textbf{130.41} \\
\bottomrule
\end{tabularx}
\end{table*}

\textbf{Future trajectory prediction.}
Table~\ref{tab:cross_region} demonstrates that \modelname{} achieves the strongest performance across all six benchmarks, ranking first on \textbf{23 of 24 metrics}.
The largest relative improvements materialize on datasets combining complex grid-like urban topologies with pronounced observation sparsity. On Xi'an, \modelname{} lowers MAE by \textbf{21.9\%} (87.88~m vs. 112.49~m), FDE by \textbf{18.4\%} (264.48~m vs. 324.18~m), MR@50 by \textbf{17.5\%} (68.66\% vs. 83.21\%), and RMSE by \textbf{10.1\%} (183.26~m vs. 203.89~m) relative to the strongest competing baseline. On WorldTrace---whose globally crowdsourced traces exhibit extreme spatial sparsity across heterogeneous road networks---\modelname{} reduces FDE by \textbf{11.0\%}, MR@50 by \textbf{12.8\%}, MAE by \textbf{11.3\%}, and RMSE by \textbf{4.8\%} over DeepMove. On dense urban taxis in Chengdu, \modelname{} cuts MR@50 by \textbf{10.1\%}, FDE by \textbf{6.1\%}, RMSE by \textbf{4.8\%}, and MAE by \textbf{4.0\%}. On longer-interval 15~s datasets (Porto and Rome Taxi, spanning 75~s horizons), \modelname{} outperforms every competing baseline across all four metrics, reducing FDE by 3.2\% on Porto and 1.9\% on Rome Taxi.

Crucially, analyzing cross-dataset patterns reveals the exact mechanism behind these gains. Flat attention architectures (Transformer, TrajBERT, and TrajFM) lack explicit spatial containment priors and struggle when trajectories traverse sparsely sampled street corridors or junctions with many possible turns. Recurrent baselines (DeepMove and DHTR) capture local temporal smoothness better than vanilla self-attention yet still conflate competing local branches inside Euclidean space. On GeoLife---a multi-modal dataset mixing pedestrian walks, cycling, and off-road traces where road-network constraints are noisier near the 50~m threshold---\modelname{} still achieves the best FDE (98.29~m), MAE (33.15~m), and RMSE (146.24~m), trailing Transformer only slightly on the binary MR@50 cutoff (24.17\% vs. 23.63\%). Lower FDE, MAE, and RMSE alongside competitive MR@50 confirm that \modelname{} suppresses severe tail deviations even when off-road movement weakens strict road-segment priors.

\textbf{Masked trajectory recovery.}
Table~\ref{tab:recovery_benchmark} confirms that the benefits of our hierarchical hyperbolic states generalize cleanly from causal future forecasting to bidirectional trajectory reconstruction.
\modelname{} ranks first across \textbf{all 12 metrics} on Chengdu, Xi'an, and Porto.
On Xi'an, \modelname{} reduces ADE by \textbf{7.5\%} (101.37~m vs. 109.64~m), MAE by \textbf{7.2\%} (61.26~m vs. 65.99~m), and RMSE by \textbf{6.5\%} (112.18~m vs. 119.95~m) relative to the strongest baseline. On Chengdu, where baselines cluster tightly around linear interpolation, \modelname{} cuts MR@50 by \textbf{7.2\%} (12.29\% vs. 13.25\%) and lowers both ADE and MAE by \textbf{5.8\%}.
On Porto's coarser 15~s traces, \modelname{} lowers ADE and MAE by \textbf{4.2\%} and RMSE by \textbf{3.8\%}. Mechanistically, when 50\% of intermediate points are hidden, local fine-grid observations become fragmented. Gated HST bridges these gaps by propagating stable neighborhood and regional corridor context across the missing span, allowing the residual head to refine straight-line interpolation and recover turns that follow the underlying road geometry.

\subsection{Fine-Grained Component Ablation}

\begin{table}[!t]
\centering
\caption{Fine-grained design ablation of HST and HMPC: Relative test MAE increase over full \modelname{} (\%). \textbf{Bold} highlights the full model reference.}
\label{tab:fine_ablation}
\scriptsize
\setlength{\tabcolsep}{3.5pt}
\renewcommand{\arraystretch}{1.12}
\begin{tabularx}{\columnwidth}{Xrrr}
\toprule
\textbf{Variant} & \textbf{WorldTrace} & \textbf{Chengdu} & \textbf{GeoLife} \\
\midrule
\rowcolor{h2mtpShade}
\textbf{\modelname{} (Full Model)} & \textbf{0.0\%} & \textbf{0.0\%} & \textbf{0.0\%} \\
\midrule
w/o parent-grid embedding ($\mathbf{e}_{i,t}^{h-1}$) & +4.8\% & +3.1\% & +1.2\% \\
w/o parent trajectory state ($\mathbf{z}_i^{h-1}$) & +6.7\% & +5.4\% & +1.8\% \\
w/o transmission gate ($\boldsymbol{\gamma}_{i,t}^h$) & +3.9\% & +2.6\% & +0.9\% \\
HMPC with in-batch negatives & +9.6\% & +6.8\% & +1.5\% \\
\midrule
Regional-scale HMPC only ($h$ = 1) & +5.8\% & +4.0\% & +1.7\% \\
Neighborhood-scale HMPC only ($h$ = 2) & +4.1\% & +3.2\% & +1.2\% \\
Local-scale HMPC only ($h$ = 3) & +3.0\% & +2.5\% & +0.9\% \\
\bottomrule
\end{tabularx}
\end{table}

\textbf{Fine-grained HST and HMPC design choices.}
Table~\ref{tab:fine_ablation} dissects individual sub-components of HST and HMPC. Within HST, removing the dynamic parent trajectory state $\mathbf{z}_i^{h-1}$ degrades MAE by up to +6.7\%, outpacing the removal of the static parent-grid embedding $\mathbf{e}_{i,t}^{h-1}$ (+4.8\%). Replacing the learned sigmoid gate $\boldsymbol{\gamma}_{i,t}^h$ with ungated parent addition still raises MAE by +3.9\% on WorldTrace and +2.6\% on Chengdu, validating that selective gating prevents coarse context from washing out sharp local trajectories. Within HMPC, replacing road-constrained Dijkstra route alternatives for standard random in-batch negatives causes the steepest single-change degradation (+9.6\% on WorldTrace and +6.8\% on Chengdu), suggesting that endpoint-matched, road-feasible hard negatives are vastly more informative than unrelated city-wide traces.
Finally, while local-scale HMPC ($h$ = 3) is the strongest individual scale (+3.0\% vs. +5.8\% for regional-only), joint supervision across all three scales consistently achieves the lowest error by aligning local road identity with its containing neighborhood and regional context.

\subsection{Route-Alternative Audit and Qualitative Visualizations}

\begin{table}[!t]
\centering
\caption{Coverage and geometric characteristics of Dijkstra route alternatives (Gen.: Generated, Acc.: Accepted, Len./Time: Path-length/travel-time ratios, Ovlp.: Segment overlap, Filt.: Filtered).}
\label{tab:detour_quality}
\scriptsize
\setlength{\tabcolsep}{1.5pt}
\renewcommand{\arraystretch}{1.12}
\begin{tabular*}{\columnwidth}{@{\extracolsep{\fill}}lrrrrrr@{}}
\toprule
\textbf{Dataset} & \textbf{Gen. (\%)} & \textbf{Acc. (\%)} & \textbf{Len.} & \textbf{Time} & \textbf{Ovlp. (\%)} & \textbf{Filt. (\%)} \\
\midrule
WorldTrace & 91.4 & 78.6 & 1.23 & 1.18 & 62.4 & 12.8 \\
Chengdu    & 94.2 & 84.9 & 1.19 & 1.15 & 66.8 & 9.3 \\
GeoLife    & 87.6 & 72.7 & 1.27 & 1.22 & 58.9 & 14.9 \\
\bottomrule
\end{tabular*}
\end{table}

\textbf{Quality of road-constrained route alternatives.}
Table~\ref{tab:detour_quality} audits the geometric realism of the Dijkstra-generated negative targets powering HMPC. Shortest-path search discovers alternative branches for 87.6\%--94.2\% of training trajectories, and 72.7\%--84.9\% satisfy all topological and kinematic quality constraints (the remaining 9.3\%--14.9\% are filtered out as disconnected, excessively circuitous, or near-duplicate paths). Accepted alternatives exhibit length ratios of 1.19--1.27 and travel-time ratios of 1.15--1.22 relative to the recorded continuation while sharing 58.9\%--66.8\% of road segments. This roughly 60\% segment overlap is mechanistically ideal: it guarantees that positive and negative targets share the same origin, destination, and macroscopic corridor while diverging precisely on intermediate local streets---forcing HMPC to focus capacity on genuine junction decision boundaries.

\begin{figure}[ht]
\centering
\includegraphics[width=\columnwidth]{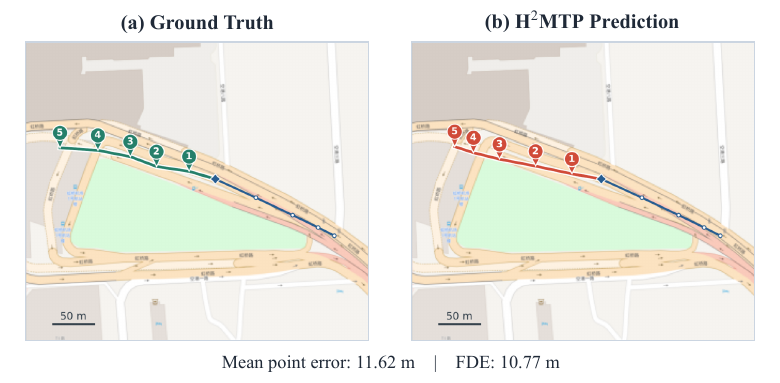}
\caption{Qualitative road-level continuation on GeoLife. Numbered pins mark prediction steps 1--5 along the curved interchange corridor. (a) Ground truth. (b) \modelname{} prediction achieving 11.62~m mean point error and 10.77~m FDE.}
\label{fig:trajectory_case_geolife}
\end{figure}

\begin{figure}[ht]
\centering
\includegraphics[width=\columnwidth]{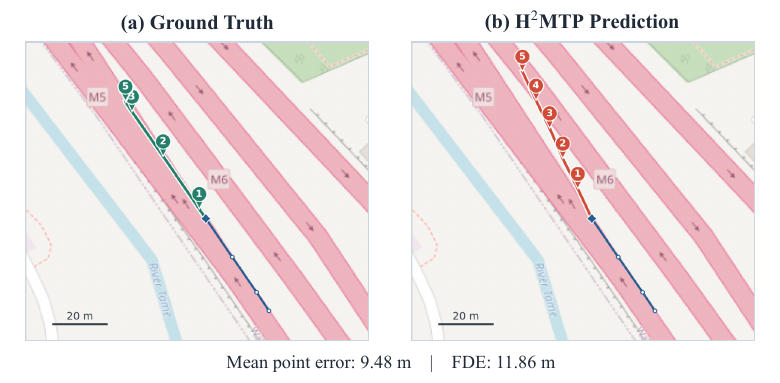}
\caption{Qualitative road-level continuation on WorldTrace. Numbered pins mark prediction steps 1--5 along a divided motorway corridor. (a) Ground truth. (b) \modelname{} prediction achieving 9.48~m mean point error and 11.86~m FDE.}
\label{fig:trajectory_case_worldtrace}
\end{figure}

\textbf{Qualitative road-level visualizations.}
Fig.~\ref{fig:trajectory_case_geolife} and Fig.~\ref{fig:trajectory_case_worldtrace} show road-level rollouts on GeoLife and WorldTrace at matched map extents, with numbered pins trace marking predicted steps $1$--$5$. In Fig.~\ref{fig:trajectory_case_geolife}, the vehicle travels along a curved urban access road adjacent to a multi-ramp interchange. \modelname{} tracks the smooth curvature closely across all five steps with an average point error of 11.62~m and FDE of 10.77~m, without drifting onto adjacent parallel ramps. In Fig.~\ref{fig:trajectory_case_worldtrace}, along a high-speed divided motorway (M5/M6 corridor), \modelname{} stays locked onto the exact active carriageway throughout the 25~s rollout with a mean point error of 9.48~m and FDE of 11.86~m despite downstream deceleration between step 3 and step 5.

\subsection{Computational Complexity and Inference Efficiency}

\begin{table*}[!t]
\centering
\caption{Analytical complexity, training-only decoupling, and architectural capability comparison across evaluated methods ($o$: prefix length, $H$: horizon, $d$: hidden dimension, $L$: Transformer depth). Shaded row highlights \modelname{}.}
\label{tab:complexity}
\scriptsize
\setlength{\tabcolsep}{3.5pt}
\renewcommand{\arraystretch}{1.12}
\begin{tabularx}{\textwidth}{@{}l
  >{\hsize=1.05\hsize\centering\arraybackslash}X
  >{\hsize=1.60\hsize\centering\arraybackslash}X
  >{\hsize=0.75\hsize\centering\arraybackslash}X
  >{\hsize=0.70\hsize\centering\arraybackslash}X
  >{\hsize=0.90\hsize\centering\arraybackslash}X
@{}}
\toprule
\textbf{Model} & \textbf{Inference Complexity} & \textbf{Training-Only Overhead} & \textbf{Spatial Containment} & \textbf{Non-Euclidean} & \textbf{Route Contrast} \\
\midrule
Linear~\cite{zhu2025unitraj} & $O(H)$ & None & None & No & No \\
DHTR~\cite{wang2020dhtr} & $O((o+H)d^2)$ & Kalman calibration & Single scale & No & No \\
DeepMove~\cite{feng2018deepmove} & $O(od^2 + o^2 d)$ & None & Single scale & No & No \\
Transformer~\cite{vaswani2017attention} & $O(L(o^2 d + od^2))$ & None & Single scale & No & No \\
TrajBERT~\cite{si2023trajbert} & $O(L(o^2 d + od^2))$ & Masked token prediction & Single scale & No & No \\
TrajFM~\cite{lin2024trajfm} & $O(L(o^2 d + od^2))$ & Multi-task pretraining & Flat multi-view & No & No \\
\midrule
\rowcolor{h2mtpShade}
\textbf{\modelname{}} & \textbf{$O(od^2 + Hd)$} & \textbf{HMPC + Offline Dijkstra (Zero Test Cost)} & \textbf{Nested 3-Scale HST} & \textbf{Poincar\'e ($\kappa=-1$)} & \textbf{3-Scale Hard Neg.} \\
\bottomrule
\end{tabularx}
\end{table*}

A common concern with multi-scale geometric architectures is whether hierarchical encoders and contrastive route supervision inflate online serving latency. Table~\ref{tab:complexity} provides an analytical comparison of sequence complexity, training-only components, inference scaling, and architectural priors across all evaluated methods, where $o$ is the observed prefix length, $H$ is the forecasting horizon, $d$ is the hidden dimension, and $L$ denotes Transformer layer depth.

Two architectural properties make \modelname{} highly cost-effective in real-time deployment. First, unlike attention-based models (DeepMove, Transformer, TrajBERT, and TrajFM) whose self-attention scales quadratically as $O(o^2 d)$ with sequence length, \modelname{} combines one Euclidean GRU with three sequential single-layer hyperbolic GRUs and a direct multi-step MLP decoder. Because all Poincar\'e origin maps ($\exp_{\mathbf{o}}^\kappa$ and $\log_{\mathbf{o}}^\kappa$) execute strictly as $O(d)$ element-wise vector operations and road-graph GNN embeddings are precomputed once for a fixed city map, inference scales strictly linearly with observation length as $O(od^2 + Hd)$. Second, the entire HMPC pipeline (comprising Dijkstra route-alternative search, future grid resampling, scale-specific target encoders $\{P_\phi^h\}_{h=1}^3$, and hyperbolic InfoNCE evaluation) is completely detached after training. Deployment retains only the compact feed-forward encoder-decoder pathway, delivering up to 21.9\% MAE reduction over SOTA baselines with no graph-search latency or contrastive memory overhead at test time.

\section{Discussion and Conclusion} \label{sec:conclusion}

Stepping back from individual metrics, our findings establish a clear architectural principle for urban trajectory learning: spatial representations should mirror the intrinsic geometry of the underlying domain rather than defaulting uniformly to flat Euclidean fusion. Continuous displacements and metric coordinates obey Euclidean kinematics, whereas nested urban grids form an exponentially branching containment tree. By honoring this geometric split, \modelname{} solves two persistent urban forecasting failures simultaneously (rescuing sparsely observed local cells through gated regional-to-local HST transmission and separating competing road continuations sharing a common corridor through multi-scale hyperbolic HMPC contrast), while discarding all contrastive and search overhead during online inference. Several practical directions merit future investigation. First, while a uniform $3\times$ nested grid ratio proved robust across all six evaluated cities, urban districts vary substantially between dense historic street grids and sprawling suburban expressways. Learning spatially adaptive grid hierarchies or continuous multi-resolution tessellations could further sharpen fine-scale precision. Second, because cell embeddings are indexed within a city's coordinate box, pairing HST with transferable relative-topology tokens or foundation-model pretraining~\cite{lin2024trajfm,wei2025transfertraj} represents a promising avenue for zero-shot cross-city deployment across unseen road networks and sampling regimes. Finally, integrating dynamic real-time traffic flow and streaming incremental road updates into the hyperbolic hierarchy can extend \modelname{} to congested non-stationary urban environments.

In summary, we presented \modelname{}, a dual-geometry hierarchical hyperbolic framework for multi-scale urban trajectory prediction and recovery. Through gated coarse-to-fine scale transmission within a shared Poincar\'e ball and training-only predictive contrast against road-constrained Dijkstra route alternatives, \modelname{} delivers strong, consistent improvements across six diverse benchmarks. It ranks first on 23 of 24 prediction metrics (up to 21.9\% MAE reduction) and all 12 recovery metrics (up to 7.2\% MAE reduction). Its inference complexity is ($O(od^2 + Hd)$), linear in the observed and predicted sequence lengths, and it remains robust when observations are sparse or routes involve multiple turns.

\FloatBarrier
\bibliographystyle{IEEEtran}
\bibliography{main}

\begin{IEEEbiography}[{\includegraphics[width=0.88in,height=0.98in,clip,keepaspectratio]{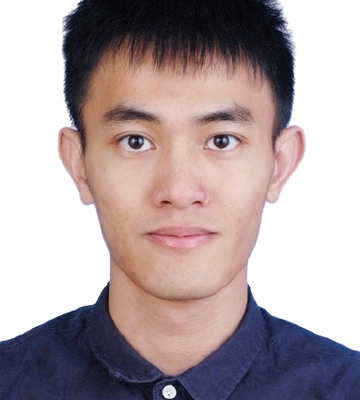}}]{Jiayang Wu}
received the B.S. degree in electronic information engineering from Guangdong Ocean University, Zhanjiang, China, in 2023, and the M.S. degree from Jinan University, Guangzhou, China, in 2026. He is currently pursuing the Ph.D. degree with the School of Engineering, Westlake University, Hangzhou, China. His research interests include data mining, artificial intelligence, and applications in biological design. He has published papers in international conferences and journals, including \textit{AAAI}, \textit{NeurIPS}, \textit{EAAI}, \textit{KBS}, \textit{TIST}, \textit{TALLIP}, \textit{TCSS}, and \textit{NN}.
\vspace{-1.5\baselineskip}
\end{IEEEbiography}

\begin{IEEEbiography}[{\includegraphics[width=0.88in,height=0.98in,clip,keepaspectratio]{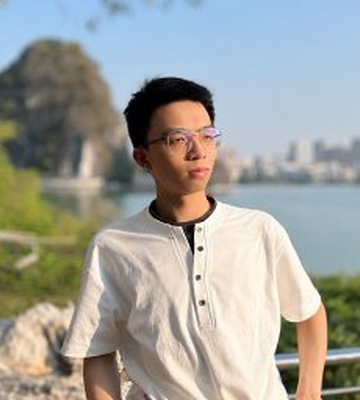}}]{Yonghao Wu}
received the B.S. degree in Electronic Information Engineering from Guangdong Ocean University in 2023 and the M.S. degree in Electronic Information Engineering from South China Normal University, Guangzhou, China, in 2026. His research interests include data mining and trajectory prediction.
\end{IEEEbiography}
\vspace{-1.5\baselineskip}

\begin{IEEEbiography}[{\includegraphics[width=0.88in,height=0.98in,clip,keepaspectratio]{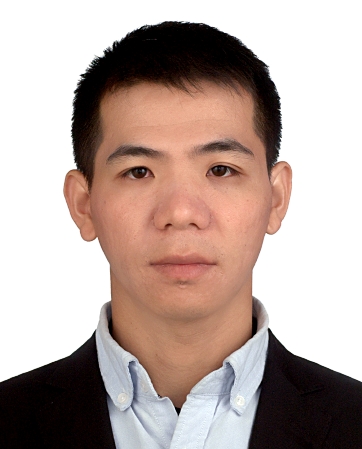}}]{Wensheng Gan}
(Member, IEEE) received the B.S. degree in computer science from South China Normal University, Guangzhou, China, in 2013 and the Ph.D. degree in computer science and technology from Harbin Institute of Technology (Shenzhen), Shenzhen, China, in 2019. He is currently an Associate Professor with the College of Cyber Security, Jinan University, Guangzhou, China. His research interests include data mining, artificial intelligence, and cybersecurity. He has published more than 250 research papers in peer-reviewed journals and international conferences.
\end{IEEEbiography}
\vspace{-1.5\baselineskip}

\begin{IEEEbiography}[{\includegraphics[width=0.88in,height=0.98in,clip,keepaspectratio]{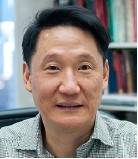}}]{Philip S. Yu}
(Life Fellow, IEEE) received the Ph.D. degree in electrical engineering from Stanford University, Stanford, CA, USA. He is a Distinguished Professor of computer science with the University of Illinois Chicago, Chicago, IL, USA, where he holds the Wexler Chair in Information Technology. Before joining academia, he worked at the IBM Thomas J. Watson Research Center. His research interests include data mining, artificial intelligence, and privacy. He has published more than 2500 research papers in peer-reviewed journals and international conferences. He received the ACM SIGKDD Innovation Award and the IEEE Computer Society Technical Achievement Award. He is a Fellow of the ACM.
\end{IEEEbiography}
\vfill

\end{document}